\documentclass{midl}

\usepackage{booktabs}
\usepackage{adjustbox}
\usepackage{xcolor}

\newcommand{\todo}[1]{\textcolor{red}{[TODO: #1]}}
\newcommand{\methodname}{PCD}

\jmlrvolume{-- Under Review}
\jmlryear{2027}
\jmlrworkshop{Full Paper -- MIDL 2027 submission}
\editors{Under Review for MIDL 2027}

\title[Reference-Free Detection of Impactful Hallucinations in SR MRI]{\methodname: Reference-Free Detection of Impactful Hallucinations in Super-Resolved MRI}

\midlauthor{\Name{Jaivardhan Biyani\nametag{$^{1}$}} \Email{jaivardhanbiyani@gmail.com}\\
\addr $^{1}$ Independent Researcher, Chennai, India \AND
\Name{G. Vadivu\nametag{$^{2}$}} \Email{vadivug@srmist.edu.in}\\
\addr $^{2}$ Department of Data Science and Business Systems, SRM Institute of Science and Technology, Kattankulathur, Chennai, India
}

\begin{document}

\maketitle

\begin{abstract}
Super-resolution (SR) turns a fast, low-resolution MRI scan into a sharper image that can be used for diagnosis. However, an SR model has to predict fine detail that the scanner did not measure. This prediction can be wrong while the image still looks normal, for example when a lesion is erased, and such an error can change the diagnosis (impactful hallucination). These errors are difficult to detect, because the true high-resolution image is not available and the diagnostic model is often confident about its wrong answer. In this work, we propose \methodname{}, a detector that checks whether the diagnosis on an SR image is supported by the measured data. We train a diffusion model that generates several alternative high-resolution images, all of which agree exactly with the measured data. We then pass the SR image and these alternatives to the diagnostic model. If the diagnoses differ, the SR image is flagged. \methodname{} was developed on a brain tumour dataset and then tested on two further datasets, with analysis plans fixed in advance: brain tumours from the Medical Segmentation Decathlon (MSD), and meniscus tears from the fastMRI knee dataset, which provides raw scanner data. On both test datasets, \methodname{} detected diagnostic errors caused by SR better than confidence, test-time augmentation, ensemble and conformal baselines. Compared with the strongest of these, the area under the ROC curve (AUROC) increased by 0.057 on MSD and by 0.053 on the knee. The gain came mainly from errors that the diagnostic model was confident about and from erased lesions. For erased meniscus tears, for example, \methodname{} reached an AUROC above 0.94, while the best baseline stayed below 0.69. Used as an alarm with a 10\% false-alarm rate, \methodname{} caught more than half of the SR-caused errors on MSD and 85--88\% on the knee.
\end{abstract}


\section{Introduction}
\label{sec:introduction}

Super-resolution (SR) reconstructs a sharp, high-resolution image from a low-resolution one \cite{srmri_chaudhari,srmri_chen}. In magnetic resonance imaging (MRI), scans are often acquired at a lower resolution on purpose, because this makes them faster. The trade-off is that the scanner records only the coarse structure of the image and not its fine detail, so an SR model has to predict this detail from patterns learned during training. The SR image can then be passed to a diagnostic model, and several studies report accuracy close to that on conventional scans \cite{walter2025srknee,chaudhari2021ajr}. However, while the image looks plausible, the predicted detail can be wrong and change the diagnosis, for example by erasing a small tumour or inventing one. Such an error is called an impactful hallucination \cite{granstedt2025hallucinations}.

Detecting impactful hallucinations is difficult. Most existing measures compare the SR image with the true high-resolution image, which is not available in practice \cite{bhadra2021hallucinations,khodakarami2026flair}. The uncertainty of the diagnostic model, such as its confidence or its disagreement across augmented inputs or several models \cite{msp_hendrycks,tta_ayhan,ensembles}, often misses these errors, because the image looks normal and the model is confident about its wrong answer \cite{anthony2024reliability}. Keeping the measured data unchanged in the SR image, known as data consistency \cite{dc_schlemper}, protects the measured information, but not the diagnosis. Consequently, a reference-free way to tell whether the diagnosis on a given SR image can be trusted is still lacking.

In this work, we propose the Posterior Consensus Detector (\methodname{}). It compares the diagnosis on the SR image with the diagnoses on several images that agree exactly with the measured data, and flags the SR image when they disagree. We evaluate \methodname{} in four experiments, and we show both where its advantage comes from and where it fails.

\section{Related Work}
\label{sec:related}

\paragraph{Hallucinations in medical imaging.} Researchers at the U.S. Food and Drug Administration define a hallucination as a believable error that may or may not affect the clinical task \cite{granstedt2025hallucinations}. \citet{bhadra2021hallucinations} define hallucinations through the part of the image that the scanner did not measure (the null space). However, their hallucination maps are computed against the true image. \citet{iagaru2026limits} show that hallucinations arise because the measurements do not determine the image uniquely, and derive limits that depend on how the data were measured. \citet{khodakarami2026flair} find that SR erases white-matter lesions far more often than it invents them, and \citet{khole2026ceiling} show that the disagreement between generated images cannot tell invented structure apart from cases that are simply hard to reconstruct. These works measure hallucinations against a reference or study them in theory. In contrast, \methodname{} flags them in a single image without a reference, at the level of the diagnosis.

\paragraph{Posterior samples for downstream tasks.} Several works pass reconstructions that fit the measurements to a downstream model. \citet{wen2024task,wen2025minimax} use the spread of a downstream model's outputs across posterior samples to build ranges with a statistical guarantee (conformal prediction), \citet{cheung2025metric} bound a clinical measurement from probabilistic CT reconstructions, and \citet{morshuis2025sdr} generate deliberately different reconstructions to find details a pathology detector might miss. \citet{joppich2021corrupted} show that the uncertainty of a classifier on corrupted images differs between correct and wrong classifications, as a first step towards detecting wrong ones, but only on handwritten digits and images of clothing. \citet{effland2025uncertainty} compute the same quantity as our posterior samples, the probability of each class given the measurements, with a Bayesian classifier evaluated on digits and faces. These methods describe how uncertain a downstream result is on average. \methodname{} instead asks whether the diagnosis on the one SR image that is actually used is supported by the measured data.

\paragraph{Checking a classifier's output.} The usual checks look at a classifier's confidence, its sensitivity to small input changes, or the disagreement of several models \cite{msp_hendrycks,tta_ayhan,ensembles}. However, unusual inputs can make a classifier more confident rather than less, and feature distances separate correct from incorrect predictions poorly \cite{anthony2024reliability}. We find the same pattern for errors caused by SR.

\section{Methodology}
\label{sec:method}

\begin{figure}[t]
\centering
\includegraphics[width=\textwidth]{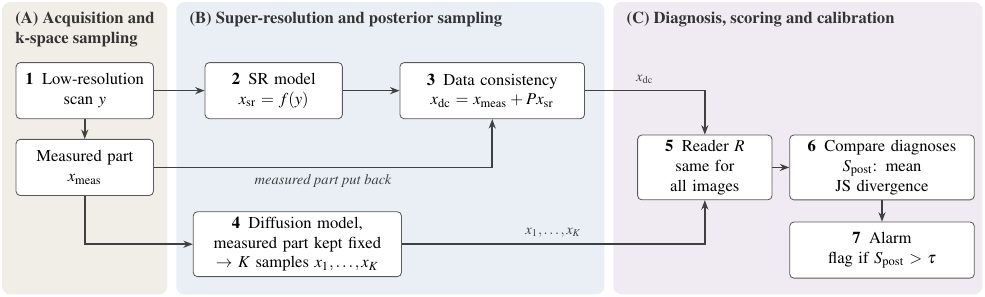}
\caption{Pipeline of the Posterior Consensus Detector (\methodname{}).}
\label{fig:pipeline}
\end{figure}

Fig.~\ref{fig:pipeline} shows the seven-step pipeline of \methodname{}. The steps are grouped into three parts, which the following subsections describe in order.

\subsection{Acquisition and k-Space Sampling}
\label{sec:method:measurement}

An MRI scanner records the frequency content of the image (k-space), and the image is computed from it afterwards. Low frequencies, near the centre of k-space, describe the broad shapes and contrast of the anatomy. High frequencies, further out, describe edges and fine detail. A low-resolution scan records only the centre of k-space.

\textbf{Step 1: Record the scan and extract the measured part.} A low-resolution scan of a high-resolution image $x$ records $y = M \mathcal{F} x$, where $\mathcal{F}$ is the Fourier transform and $M$ is a binary mask that is 1 on the recorded frequencies and 0 elsewhere. Every image can be split into two parts. The measured part, $x_{\mathrm{meas}} = \mathcal{F}^{-1} M \mathcal{F} x$, is fixed by the scan. It can be computed directly from $y$ by placing the recorded frequencies back into an empty k-space and transforming it into an image. The unmeasured part (null space), $P x$ with $P = \mathcal{F}^{-1} (I - M) \mathcal{F}$, is not recorded at all. Therefore, any content that a super-resolution model places there is a guess \cite{bhadra2021hallucinations}.

\subsection{Super-Resolution and Posterior Sampling}
\label{sec:method:generation}

\textbf{Step 2: Super-resolve the scan.} A super-resolution model $f$ takes the low-resolution scan and produces a high-resolution image $x_{\mathrm{sr}} = f(y)$. The SR model is treated as a black box, so \methodname{} can be used with any SR model. We use four widely used architectures: SRCNN \cite{srcnn}, EDSR \cite{edsr}, SwinIR \cite{swinir} and Real-ESRGAN \cite{realesrgan}.

\textbf{Step 3: Restore the measured data.} The SR model may also change the frequencies that the scanner recorded. We therefore put these frequencies back exactly as measured and keep the rest of the SR image (data consistency): $x_{\mathrm{dc}} = x_{\mathrm{meas}} + P x_{\mathrm{sr}}$, where $P$ keeps only the frequencies that were not recorded. Which frequencies are recorded depends on the scanner and its settings, and is given by the mask $M$ from Step~1. The resulting image $x_{\mathrm{dc}}$ is the image that \methodname{} checks. Because its recorded frequencies are exact, any disagreement found in the later steps comes from what the SR model added.

\textbf{Step 4: Sample alternative images.} We train a conditional diffusion model, a generative model that starts from random noise and removes it step by step until an image remains \cite{ddpm}. It is given the measured part $x_{\mathrm{meas}}$ and generates only the unmeasured part. After every denoising step, the current estimate is projected onto the unmeasured part with $P$, so that the measured frequencies can never change. Each finished sample is therefore $x_k = x_{\mathrm{meas}} + r_k$, where the generated part $r_k$ contains only unmeasured frequencies ($P r_k = r_k$), so every sample agrees exactly with the scan. Different random starting noise gives different samples. Together, the $K$ samples describe which high-resolution images are plausible given the measured data (posterior samples).

The diffusion model is a U-Net with about 23 million parameters \cite{unet,ddpm}. It is trained to predict the velocity of the noising process (v-prediction) under a cosine noise schedule \cite{vpred,cosine}. Samples are generated with 25 steps of the deterministic DDIM sampler \cite{ddim}. Each sample starts from a fixed random seed derived from the image, so every sample can be reproduced exactly.

\subsection{Diagnosis, Scoring and Calibration}
\label{sec:method:score}

\textbf{Step 5: Diagnose every image.} A classifier $R$ (the reader) looks at an image and outputs a probability for each diagnosis. The reader is the existing diagnostic model and is used unchanged. We pass the data-consistent super-resolved image and every posterior sample through the same reader. Our main reader, R1, is a ResNet-18 \cite{resnet} that was pre-trained on natural images (ImageNet) \cite{imagenet} and then fine-tuned on high-resolution MRI. To test whether the results depend on the reader, we also use four other readers: EfficientNet-B0 (R2) \cite{efficientnet}, a ResNet-18 trained on SR outputs (R3), a ResNet-18 trained on degraded images (R4, degradation-aware) and ConvNeXt-Tiny (R5) \cite{convnext}. Details are given in Appendix~\ref{app:details}. All readers are trained with the same settings: the AdamW optimiser \cite{adamw}, a cosine learning-rate schedule \cite{sgdr}, early stopping on validation performance, and light geometric and intensity augmentation.

\textbf{Step 6: Compare the diagnoses.} For each SR image, we compare the reader's output on the SR image with its output on each posterior sample, one sample at a time. Each comparison uses the Jensen--Shannon divergence \cite{lin_js}, a symmetric measure of the difference between two probability distributions that is zero when they are identical:
\begin{equation}
\mathrm{JS}(p, q) = H\!\left(\tfrac{p + q}{2}\right) - \tfrac{1}{2}\big(H(p) + H(q)\big),
\end{equation}
where $H$ is the entropy in bits. Our main score is the average of these $K$ divergences:
\begin{equation}
S_{\mathrm{post}}(x_{\mathrm{dc}}) = \frac{1}{K} \sum_{k=1}^{K} \mathrm{JS}\big(R(x_{\mathrm{dc}}),\, R(x_k)\big).
\end{equation}
A high value means that the posterior samples lead the reader to a different diagnosis than the super-resolved image does. In other words, the measured data do not support that diagnosis.

We also evaluate a combined score, MAX, which brings together three signals. The first is $S_{\mathrm{post}}$. The second is the disagreement between the reader's output on the data-consistent SR image and its outputs on images from other super-resolution models applied to the same scan ($S_{\mathrm{swap}}$). The third is the reader's own lack of confidence, one minus its highest probability. Because the three signals have different scales, each is first converted to a percentile with respect to reference images that are not being tested, and MAX is the largest of the three percentiles.

\textbf{Step 7: Calibrate the alarm.} We set the threshold $\tau$ with split conformal prediction \cite{conformal_ab}, so that the share of correctly diagnosed images that are flagged by mistake (the false-alarm rate) stays at or below a chosen level $a$. Using a calibration set of images that the reader diagnoses correctly, with scores $s_1, \dots, s_n$, the threshold is the $\lceil (1 - a)(n + 1) \rceil / n$ empirical quantile of these scores, and an image is flagged when its score exceeds the threshold. If the calibration images and the new images are exchangeable, this guarantees a false-alarm rate of at most $a$ on average. We use $a = 0.10$.

\section{Experimental Protocol}
\label{sec:design}

We tested \methodname{} in four experiments, which we ran in the order presented below. Experiment~1 was used to develop the method, and Experiments~2 and~3 were used to confirm it under analysis plans that fixed the readers, target models, main comparison and statistical tests before any model was trained on their data. Table~\ref{tab:T1_experiments} summarises the setup. In every experiment, the images are split into five folds by patient, so that the same patient never appears in both training and test data, and every image is tested exactly once. Full details are given in Appendix~\ref{app:details}.

\IfFileExists{tables/T1_experiments.tex}{\begin{table}[t]
\centering
\caption{Setup of the four experiments. Readers in brackets were used only in exploratory analyses, and ZS marks zero-shot SR models.}
\label{tab:T1_experiments}
\footnotesize
\setlength{\tabcolsep}{4pt}
\adjustbox{max width=\linewidth}{%
\begin{tabular}{llllcccl}
\toprule
 & Dataset and task & Low-resolution scan & Target SR models & Readers & $K$ & Test images & Analysis plan \\
 & & & & & & (patient groups) & \\
\midrule
Exp.~1 & FS-P5: glioma, meningioma & centre $64^2$ of $256^2$, & SwinIR (FS-P5), EDSR (IXI), & R1, R2, R3 & 16 & 3061 (199) & development \\
 & or pituitary tumour & simulated from images & EDSR (ZS), Real-ESRGAN (ZS) & [R4, R5] & & & \\
Exp.~2 & MSD: tumour present & centre $64^2$ of $256^2$, & SwinIR (MSD), EDSR (IXI), & R1, R2, R5 & 8 & 4607 (344) & fixed in advance \\
 & or absent & simulated from images & EDSR (ZS), Real-ESRGAN (ZS) & [R4] & & & \\
Exp.~3 & fastMRI knee: meniscus & centre $80^2$ of $320^2$, & EDSR, SwinIR, SRCNN & R1, R4 & 8 & 37775 (556) & fixed in advance \\
 & tear present or absent & raw k-space & (all trained on knee) & & & & (one amendment) \\
Exp.~4 & fastMRI knee, fold 0 & four acquisition & as Exp.~3 & R1 & 8 & 7729 (112) & exploratory \\
 & & conditions (Table~\ref{tab:T4_mismatch}) & & & & & \\
\bottomrule
\end{tabular}%
}
\end{table}
}{\todo{Table T1}}

\paragraph{Experiment 1: Development on simulated brain scans.} We used the Figshare brain tumour slices of three tumour types \cite{figshare_cheng}, which we refer to as FS-P5, cropped to the brain and resized to $256 \times 256$ pixels. Because the raw k-space is not available, the k-space was computed from the stored images and only its central quarter was kept in each direction. We tested three kinds of target SR models: one trained on the same dataset, one trained on another brain dataset (IXI)\footnote{\url{https://brain-development.org/ixi-dataset/}}, and two used without any MRI training (zero-shot), with weights trained on natural images. The diffusion model was pre-trained on IXI and fine-tuned on each training fold.

\paragraph{Experiment 2: Confirmatory test on an unseen brain dataset.} We used tumour-present and tumour-absent slices from the Medical Segmentation Decathlon (MSD) \cite{msd_antonelli}, matched by position in the head so that position alone does not reveal the answer. Preprocessing, the low-resolution scan and the SR models follow Experiment~1. The only change to the SR models is that the one trained on the same dataset (SwinIR) is now trained on MSD.

\paragraph{Experiment 3: Confirmatory test on raw k-space.} Simulating k-space from processed images can make reconstruction look easier than it is \cite{shimron2022crimes}. We therefore used fully sampled single-coil knee scans from fastMRI \cite{fastmri_zbontar,fastmri_knoll} with meniscus tear labels from fastMRI+ \cite{fastmriplus_zhao}, and kept the central $80 \times 80$ of the raw k-space. The SR and diffusion models were trained from scratch on the knee data.

\paragraph{Experiment 4: Test of a wrong acquisition assumption.} \methodname{} assumes that it knows exactly how the scanner recorded the data. On the first knee fold, we simulated acquisitions that differ from this assumption, an unknown smoothing filter and a smaller recorded box, and ran the whole pipeline again for each (Appendix~\ref{app:details}). This experiment is exploratory.

\section{Evaluation}
\label{sec:evaluation}

\paragraph{Error definitions.} The errors we want to catch are those caused by SR. The main event (T2) is therefore an image that the reader diagnoses correctly at high resolution but wrongly after SR. For the tumour and tear tasks, T2 errors are further split into erased lesions and invented lesions.

\paragraph{Baselines.} We compare $S_{\mathrm{post}}$ with six groups of existing checks: (i) the classifier's confidence, measured by one minus its highest probability, its entropy and its margin \cite{msp_hendrycks}; (ii) the variance of its prediction under test-time augmentation \cite{tta_wang,tta_ayhan}; (iii) the disagreement of an ensemble of three readers \cite{ensembles}; (iv) the pixel variance across SR models; (v) the task-based conformal methods of \citet{wen2024task,wen2025minimax}; and (vi) the Mahalanobis feature distance \cite{mahalanobis}. The main comparison uses the best of groups (i) to (iv), chosen separately for each SR model on the test data itself, which favours the baselines.

\paragraph{Metrics and statistics.} Detection is measured with the area under the ROC curve (AUROC) for separating T2 images from all others, where 0.5 means random guessing. The main comparison is the difference in AUROC between $S_{\mathrm{post}}$ and the best baseline, with reader R1. For the alarm, we report the false-alarm rate among correctly diagnosed images and the share of T2 errors caught. Confidence intervals are 95\% intervals from 10,000 bootstrap resamples of patients (Appendix~\ref{app:details}).

\section{Results}
\label{sec:results}

Table~\ref{tab:main} summarises the main results for every dataset and SR model. Each subsection below states one finding. All results use the main reader R1 unless stated otherwise.

\IfFileExists{tables/T_main.tex}{\begin{table}[t]
\centering
\caption{Main results with reader R1, for each dataset and SR model.}
\label{tab:main}
\footnotesize
\setlength{\tabcolsep}{4pt}
\adjustbox{max width=\linewidth}{%
\begin{tabular}{llrcccccc}
\toprule
 & & & \multicolumn{3}{c}{Detection (AUROC)} & \multicolumn{2}{c}{Confident errors flagged} & Alarm \\
\cmidrule(lr){4-6}\cmidrule(lr){7-8}
Dataset & SR model & Errors & \methodname{} & BB & $\Delta$ [95\% CI] & \methodname{} & BB & caught \\
\midrule
FS-P5 & SwinIR (FS-P5) & 844 & 0.942 & 0.787 (Ent) & 0.155 [0.117, 0.200] & 43\% & 0\% & 82\% \\
(dev.) & EDSR (IXI) & 906 & 0.946 & 0.778 (Ent) & 0.168 [0.129, 0.211] & 46\% & 0\% & 82\% \\
 & EDSR (ZS) & 782 & 0.931 & 0.774 (Ent) & 0.157 [0.117, 0.202] & 50\% & 0\% & 79\% \\
 & Real-ESRGAN (ZS) & 803 & 0.934 & 0.802 (MI) & 0.132 [0.097, 0.166] & 78\% & 23\% & 96\% \\
 & \textit{Mean} & & & & \textit{0.153 [0.127, 0.183]} & & & \\
\midrule
MSD & SwinIR (MSD) & 383 & 0.858 & 0.822 (MSP) & 0.036 [0.006, 0.065] & 59\% & 0\% & 55\% \\
 & EDSR (IXI) & 386 & 0.863 & 0.811 (MSP) & 0.052 [0.020, 0.085] & 60\% & 0\% & 58\% \\
 & EDSR (ZS) & 405 & 0.874 & 0.808 (TTA) & 0.066 [0.043, 0.088] & 64\% & 12\% & 62\% \\
 & Real-ESRGAN (ZS) & 428 & 0.871 & 0.795 (TTA) & 0.076 [0.051, 0.101] & 74\% & 12\% & 57\% \\
 & \textit{Mean} & & & & \textit{0.057 [0.039, 0.075]} & & & \\
\midrule
Knee & EDSR & 1613 & 0.950 & 0.901 (TTA) & 0.050 [0.039, 0.060] & 93\% & 18\% & 85\% \\
 & SwinIR & 2192 & 0.956 & 0.902 (TTA) & 0.054 [0.047, 0.061] & 89\% & 19\% & 87\% \\
 & SRCNN & 2074 & 0.955 & 0.900 (TTA) & 0.055 [0.047, 0.063] & 91\% & 18\% & 88\% \\
 & \textit{Mean} & & & & \textit{0.053 [0.045, 0.061]} & & & \\
\bottomrule
\end{tabular}%
}
\par\smallskip\parbox{\linewidth}{\scriptsize Detection: how well \methodname{} and the best baseline (BB) find SR-caused errors (AUROC). Confident errors: errors the reader made with at least 90\% confidence. The column gives the share of them that each method flags among its top 10\% of images. Alarm: the share of errors \methodname{} catches at a 10\% false-alarm rate. Ent: entropy. MI: ensemble disagreement. MSP: one minus the highest probability. TTA: test-time augmentation. ZS: zero-shot.}
\end{table}
}{}

\subsection{\methodname{} Outperforms Every Baseline}
\label{sec:results:primary}

\methodname{} detected SR-caused errors better than the best baseline for every SR model in all three experiments (Table~\ref{tab:main}, Detection). The gain is largest in Experiment~1, which was used for development. It is smaller in Experiments~2 and~3, but above zero for every SR model, including for SR models that never saw MRI during training. The conformal methods of Wen et al.\ and the Mahalanobis distance were both weaker than the best baseline. The secondary score MAX is reported in Appendix~\ref{app:results}.

\subsection{The Gain Comes from Confident Errors and Erased Lesions}
\label{sec:results:errors}

\begin{figure}[t]
\centering
\includegraphics[width=\linewidth]{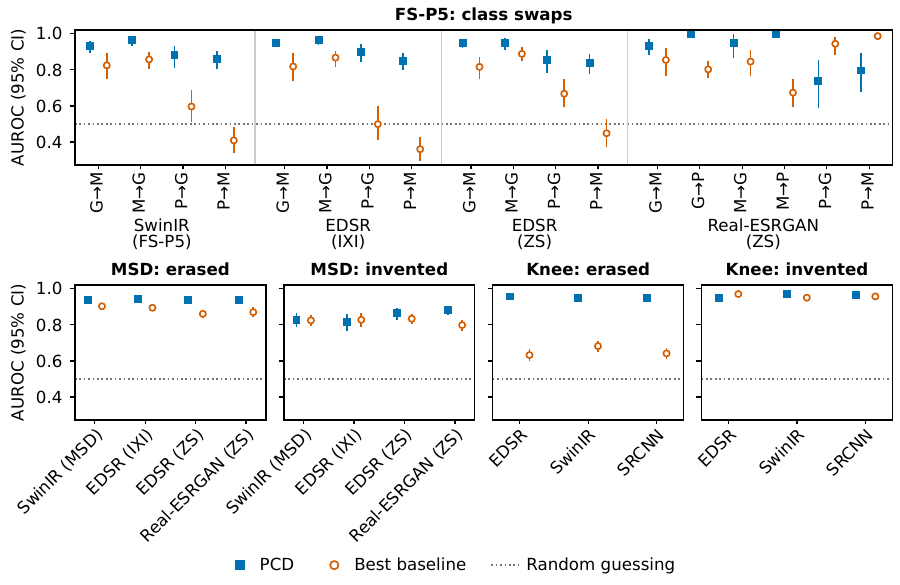}
\caption{How well \methodname{} (squares) and the best baseline (circles) detect each type of SR-caused error. Bars show 95\% confidence intervals, and the dotted line marks random guessing. G, M, P: glioma, meningioma, pituitary tumour. ZS: zero-shot.}
\label{fig:F2}
\end{figure}

Fig.~\ref{fig:F2} splits the errors by type. When SR erases a meniscus tear, the knee looks normal and the reader is confidently wrong, so the baselines struggle, while \methodname{} detects most of these errors. On FS-P5, a pituitary tumour read as a meningioma is detected by the best baseline at worse than random for three of the four SR models, but well by \methodname{}. Both errors share one cause: the reader is confident about its wrong answer. Among such confident errors, the best baseline flags at most 23\%, while \methodname{} flags 43--93\% (Table~\ref{tab:main}, Confident errors).

\subsection{The Gain Is Not Explained by Case Difficulty}
\label{sec:results:difficulty}

\begin{figure}[t]
\centering
\includegraphics[width=\linewidth]{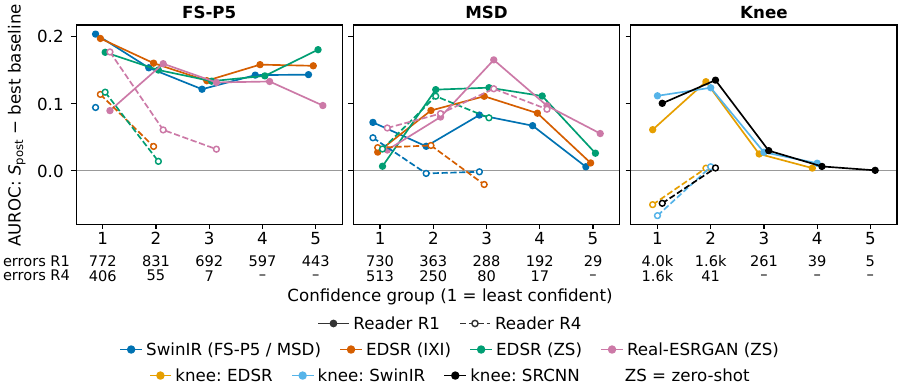}
\caption{Gain in AUROC of \methodname{} over the best baseline when the images are split into five groups by reader confidence (1 = least confident). Solid lines: reader R1. Dashed lines: reader R4. Numbers below each group: SR-caused errors for R1 and R4.}
\label{fig:F4}
\end{figure}

One concern is that the samples disagree mainly on images that are hard anyway, so that $S_{\mathrm{post}}$ would only measure difficulty \cite{khole2026ceiling}. We therefore split the images into five equal groups by the reader's confidence on the high-resolution image. For the main reader R1, \methodname{} was at least as good as the best baseline in every group of every experiment (Fig.~\ref{fig:F4}). Its advantage is therefore not limited to the cases that are hard for the reader. For the degradation-aware reader R4, the picture is mixed.

\subsection{The Alarm Keeps Its False-Alarm Rate}
\label{sec:results:alarm}

With the threshold set for at most 10\% false alarms, the achieved rate stayed between 9.6\% and 10.5\% in every case. At this setting, \methodname{} caught 79--96\% of SR-caused errors on FS-P5, 55--62\% on MSD and 85--88\% on the knee (Table~\ref{tab:main}, Alarm). Calibrating on separate validation patients gave similar results (Appendix~\ref{app:results}).

\subsection{Data Consistency Does Not Protect the Diagnosis}
\label{sec:results:dc}

Every image that \methodname{} checks already agrees exactly with the measured data. Nevertheless, on MSD more than 99\% of the tumours that the reader missed on the SR image were still clearly visible in the measured data. On FS-P5, data consistency lowered the rate of class swaps for 9 of 10 SR models, but only slightly. Data consistency therefore protects the measured pixels, but not the diagnosis.

\section{Discussion and Conclusion}
\label{sec:discussion}

\paragraph{Source of the gain.} The posterior samples act as references that the scan cannot rule out. When SR erases a lesion that the measured data still allow, some samples show the lesion, the reader diagnoses it on those samples, and the disagreement raises the flag. Confidence-based checks see only the single SR image, which looks normal.

\paragraph{Application.} \methodname{} is most useful for diagnostic models trained on high-resolution images, which is the usual situation when SR is added in front of an existing model. It needs no reference image, can be used with any SR model and reader, and its false-alarm rate can be chosen in advance.

\paragraph{Limitations.} First, the samples are more alike than they should be, and when they agree on a wrong diagnosis the error is missed. This happened for 3.5\% of knee slices, 6.2\% of FS-P5 images and 14.3\% of MSD slices, which helps explain the smaller gain on MSD. Second, for a reader trained on degraded images (R4), SR causes few errors and \methodname{} adds little. Third, \methodname{} needs to know how the scanner recorded the data: an unknown filter reduced its gain by about 40\% in Experiment~4, and modelling the filter restored it (Appendix~\ref{app:results}). Finally, the brain k-space was simulated, no measurement noise was added, and multi-coil data remain untested.

\paragraph{Conclusion.} SR can produce believable images that change the diagnosis, and the diagnostic model is often confident about these errors. \methodname{} detects them without a reference image by checking whether the diagnosis agrees with images that fit the measured data. On two test datasets, one with raw scanner data, it outperformed every baseline and worked as an alarm with a chosen false-alarm rate.

\clearpage
\midlacknowledgments{We thank the providers of the fastMRI, fastMRI+, Medical Segmentation Decathlon, IXI and Figshare brain tumour datasets for making their data publicly available.}

\bibliography{references}

\appendix
\section{Experimental Details}
\label{app:details}
\subsection{Experiment 1: Development on Simulated Brain Scans}

The first experiment asks whether \methodname{} can detect errors caused by super-resolution in a three-class diagnosis.

\begin{itemize}
    \item \textbf{Data:} the Figshare brain tumour dataset \cite{figshare_cheng}, which contains contrast-enhanced T1-weighted MRI slices of three tumour types: glioma, meningioma and pituitary tumour.
    \item \textbf{Preprocessing:} each slice is cropped to the brain, padded to a square and resized to $256 \times 256$ pixels. The public metadata do not identify patients reliably. Therefore, we group images by patient identifier, by identical pixels and by near-identical appearance, and we keep each group in one fold.
    \item \textbf{Low-resolution scan:} the raw k-space is not available, so we compute k-space from the stored images and keep the central quarter of the frequencies in each direction. This reduces the resolution by a factor of four in each direction.
    \item \textbf{Super-resolution models:} the four target models cover three situations. SwinIR is trained on the training folds of FS-P5 itself. EDSR is trained on another brain MRI dataset (IXI)\footnote{\url{https://brain-development.org/ixi-dataset/}}. EDSR and Real-ESRGAN are also used with public weights trained on natural images only (zero-shot). Six further models of the same architectures are used only to compute $S_{\mathrm{swap}}$ and one of the baselines. All trained models use an L1 loss, the Adam optimiser \cite{adam} and 32,000 training iterations, and we keep the checkpoint with the best validation image quality.
    \item \textbf{Diffusion model:} the model is first trained on the IXI dataset and then fine-tuned on the training folds of FS-P5. Training stops by a rule that was fixed before training. The amount of added randomness in the sampler was chosen on validation data, and the fully deterministic setting ($\eta = 0$) was selected. We draw $K = 16$ samples per image.
    \item \textbf{Readers:} R1, R2 and R3, with R3 trained on the outputs of the IXI-trained EDSR. R4 and R5 were added later in exploratory analyses.
\end{itemize}

\subsection{Experiment 2: Confirmatory Test on an Unseen Brain Dataset}

The second experiment asks whether the result holds on a second brain dataset and a different diagnostic task. Its analysis plan, including the readers, target models, main comparison and statistical tests, was saved in version control before any model was trained on its data.

\begin{itemize}
    \item \textbf{Data:} contrast-enhanced T1-weighted volumes from the labelled cases of the brain tumour task of the Medical Segmentation Decathlon (MSD) \cite{msd_antonelli}. From each volume, we take axial slices that contain a sufficiently large tumour (tumour present) and slices that are at least five slices away from any tumour (tumour absent). We then match them by position in the head, so that position alone does not reveal the answer.
    \item \textbf{Preprocessing:} intensities are scaled within the brain, and each slice then goes through the same steps as in Experiment~1. Images are grouped by case and by near-identical appearance across cases.
    \item \textbf{Low-resolution scan:} as in Experiment~1. Note that the MSD slices were enlarged to $256 \times 256$ from smaller crops, so they had already been interpolated before k-space was computed.
    \item \textbf{Super-resolution models:} the same three situations as in Experiment~1, with SwinIR now trained on MSD. Three further models are used only to compute $S_{\mathrm{swap}}$ and one of the baselines. Training is as in Experiment~1.
    \item \textbf{Diffusion model:} pre-trained on IXI as before and fine-tuned on the training folds of MSD. We draw $K = 8$ samples per image.
    \item \textbf{Readers:} R1, R2 and R5. R4 was added in exploratory analyses.
    \item \textbf{Scores:} $S_{\mathrm{post}}$ is the main score, and MAX was named in the plan as the secondary score.
\end{itemize}

\subsection{Experiment 3: Confirmatory Test on a Knee Dataset with Raw k-Space}

In both brain experiments, k-space was computed from images that had already been processed. As shown by \citet{shimron2022crimes}, this can make reconstruction look easier than it is with the data a scanner actually records. The third experiment therefore asks whether the result holds when \methodname{} starts from raw k-space. As in Experiment~2, the analysis plan was saved before any model was trained.

\begin{itemize}
    \item \textbf{Data:} fully sampled single-coil knee scans from the fastMRI dataset \cite{fastmri_zbontar,fastmri_knoll}, which provides the raw k-space recorded by the scanner. Meniscus tear labels come from the fastMRI+ annotations \cite{fastmriplus_zhao}. We exclude only the outermost slices of each volume, by a rule that does not use the labels. Images are grouped by patient.
    \item \textbf{Preprocessing:} the image is computed from the raw k-space and cropped to $320 \times 320$ pixels. It is complex-valued, and all models work on its real and imaginary parts.
    \item \textbf{Low-resolution scan:} the central $80 \times 80$ frequencies of the raw k-space, again a factor of four in each direction.
    \item \textbf{Super-resolution models:} EDSR, SwinIR and SRCNN, all trained from scratch on the knee training folds with the same settings as before.
    \item \textbf{Diffusion model:} trained from scratch on the knee training folds, without IXI pre-training, and with the same stopping rule. We draw $K = 8$ samples per image.
    \item \textbf{Readers:} R1, and R4 as the secondary reader named in the plan. Before anything else was trained, R1 had to reach a validation AUROC of at least 0.85 on the first fold. The test data were not used for this check.
    \item \textbf{Scores:} as in Experiment~2. One amendment to the plan, which defined a calibration subset of the validation patients, was saved before any sampling.
\end{itemize}

\subsection{Experiment 4: Test of a Wrong Acquisition Assumption}

\methodname{} assumes that it knows exactly how the scanner recorded the data. In the fourth experiment, we tested what happens when this assumption is wrong. This experiment was not part of a saved plan and is exploratory. On the first knee fold, we simulated the low-resolution scan in four ways, ran the whole check again for each, and recalibrated the alarm. Except in the last condition, \methodname{} itself still assumed the acquisition of Experiment~3.
\begin{itemize}
    \item \textbf{M0, matched:} the scan is acquired exactly as \methodname{} assumes.
    \item \textbf{M1, unknown filter:} the scanner smooths the edges of the recorded frequencies with a filter (Tukey window) that \methodname{} does not know about.
    \item \textbf{M2, smaller box:} the scanner records only the central $72 \times 72$ of the $80 \times 80$ frequencies that \methodname{} assumes.
    \item \textbf{M1k, filter known:} as M1, but the filter is included in \methodname{}'s description of the acquisition.
\end{itemize}

\subsection{Readers}
To test whether the results depend on the reader, we also use four other readers:
\begin{itemize}
    \item \textbf{R2 and R5:} EfficientNet-B0 \cite{efficientnet} and ConvNeXt-Tiny \cite{convnext}, trained on high-resolution images like R1.
    \item \textbf{R3:} a ResNet-18 trained on the data-consistent outputs of one super-resolution model, so that it is used to super-resolved images.
    \item \textbf{R4:} a ResNet-18 trained on a random mix of high-resolution images and twelve kinds of degraded images, so that it is used to low-quality input (degradation-aware).
\end{itemize}
All readers are trained with the same settings: the AdamW optimiser, a cosine learning-rate schedule, early stopping on validation performance, and light geometric and intensity augmentation.

\subsection{Evaluation Details}

All four experiments were evaluated in the same way. This section describes what counts as an error, which baselines \methodname{} is compared with, and how the comparison is measured.

\paragraph{Error Definitions.}

The errors we want to catch are those caused by super-resolution. We define them by comparing the reader's diagnosis on the high-resolution image with its diagnosis on the super-resolved image:
\begin{itemize}
    \item \textbf{SR-caused error (T2, main event):} the reader is correct on the high-resolution image but wrong on the super-resolved one.
    \item \textbf{Erased lesion:} a T2 error in which the lesion is present in truth and on the high-resolution image, but absent on the super-resolved image. This split applies to the tumour-present and tear-present tasks.
    \item \textbf{Invented lesion:} the reverse, a T2 error in which the lesion is absent in truth and on the high-resolution image, but present on the super-resolved image.
    \item \textbf{Secondary events:} any error on the super-resolved image (T1), and any change of diagnosis between the two images (T3).
\end{itemize}

\paragraph{Baselines.}

We compare $S_{\mathrm{post}}$ with checks that are commonly used to decide whether a classifier's output can be trusted:
\begin{itemize}
    \item \textbf{Confidence:} one minus the highest predicted probability, the entropy of the prediction, and one minus the gap between the two highest probabilities \cite{msp_hendrycks}.
    \item \textbf{Test-time augmentation:} the variance of the prediction across the image, its mirror image and four small shifts \cite{tta_wang,tta_ayhan}.
    \item \textbf{Ensemble disagreement:} the mutual information between three ResNet-18 readers trained with different random seeds \cite{ensembles}.
    \item \textbf{Pixel uncertainty:} the per-pixel variance across the outputs of all super-resolution models for the same scan.
    \item \textbf{Task-based conformal methods:} the methods of \citet{wen2024task,wen2025minimax}, which use posterior samples to place a range with a statistical guarantee around the classifier's output. This comparison was planned for the knee and exploratory elsewhere.
    \item \textbf{Feature distance:} the Mahalanobis distance of the reader's internal features from the training data \cite{mahalanobis}, in exploratory analyses on the two brain datasets.
\end{itemize}
For the main comparison, we compare against the best of the first four groups, chosen separately for each super-resolution model as the one that scores highest on the test data itself. This choice favours the baselines.

\paragraph{Metrics.}

\begin{itemize}
    \item \textbf{AUROC:} how well a score separates T2 images from all other images, measured by the area under the ROC curve. It is the probability that a randomly chosen T2 image receives a higher score than a randomly chosen other image, so 0.5 means random guessing and 1.0 means perfect detection.
    \item \textbf{Main comparison:} the difference in AUROC between $S_{\mathrm{post}}$ and the best baseline, using reader R1 and averaged over the target super-resolution models.
    \item \textbf{Alarm:} the false-alarm rate among correctly diagnosed images, and the share of T2 errors that are caught.
    \item \textbf{Alarm calibration:} the calibration images come from a different half of the patients than the images the alarm is applied to (two-fold cross-fitting). For FS-P5 and the knee, we also calibrate on separate validation patients.
\end{itemize}

\paragraph{Statistics.}

\begin{itemize}
    \item \textbf{Confidence intervals:} 95\% percentile intervals from 10,000 bootstrap resamples of patient groups \cite{efron_bootstrap} (seed 1234).
    \item \textbf{p-values:} two-sided bootstrap p-values.
    \item \textbf{Multiple testing:} secondary comparisons are corrected with the Holm method \cite{holm} within the families defined in each analysis plan.
    \item \textbf{Independent check:} all three mean differences were recomputed by an independent script and matched to four decimal places.
\end{itemize}

\clearpage
\section{Additional Results}
\label{app:results}

\begin{figure}[p]
\centering
\IfFileExists{figures/F3_examples.pdf}{\includegraphics[width=\linewidth,height=0.85\textheight,keepaspectratio]{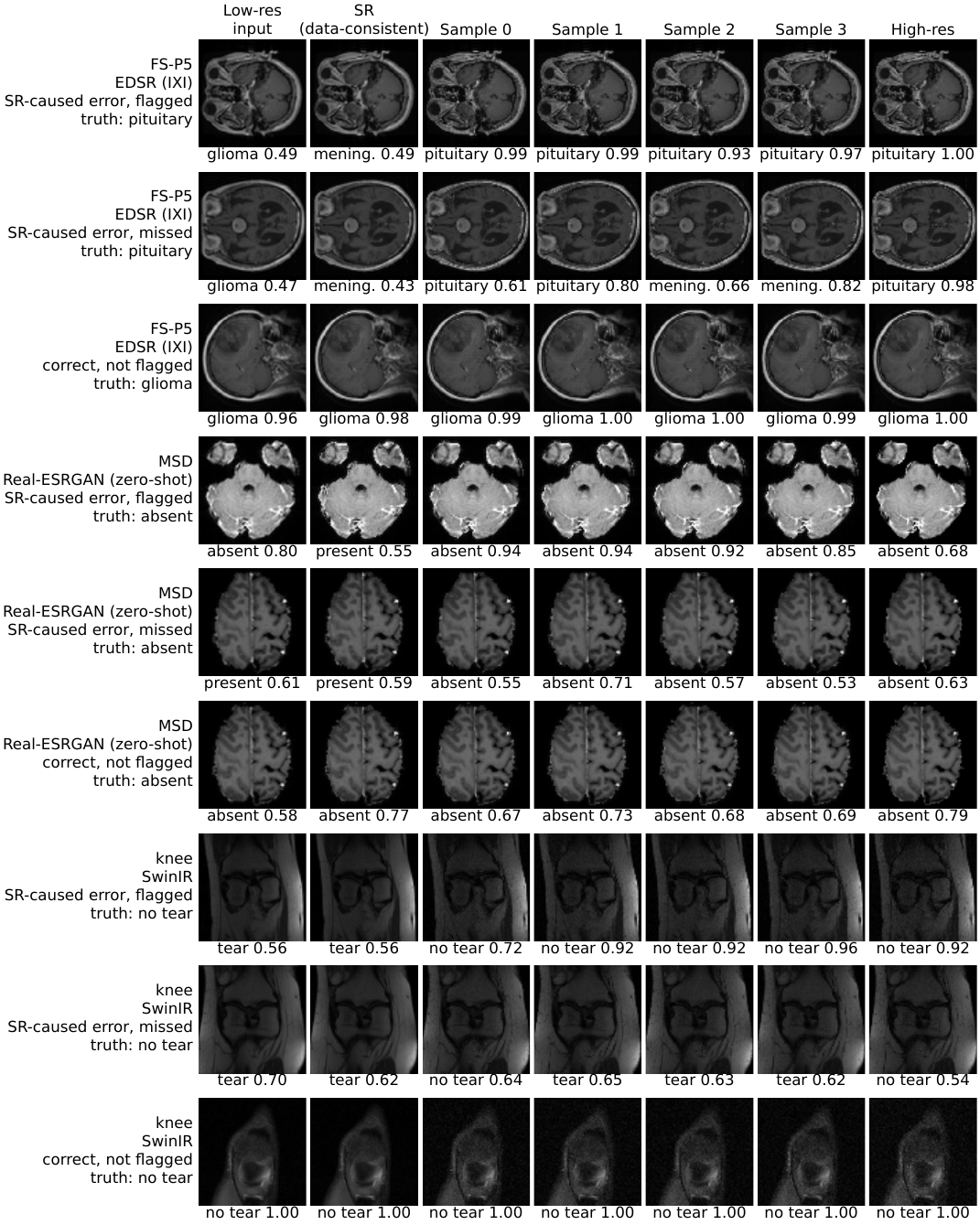}}{}
\caption{Examples from each dataset: an SR-caused error that \methodname{} flags, one that it misses, and a correct diagnosis that it does not flag. The examples were chosen at random by a rule fixed before any image was viewed.}
\label{fig:F3}
\end{figure}

\IfFileExists{tables/T3_conformal_alarm.tex}{\begin{table}[!htbp]
\centering
\caption{The alarm at a 10\% false-alarm target, for $S_{\mathrm{post}}$ and MAX with reader R1. The threshold is set on one half of the test patients and applied to the other half (two-fold cross-fitting).}
\label{tab:T3_conformal_alarm}
\footnotesize
\setlength{\tabcolsep}{6pt}
\adjustbox{max width=\linewidth}{%
\begin{tabular}{llcccc}
\toprule
 &  & $S_{\mathrm{post}}$ & $S_{\mathrm{post}}$ & MAX & MAX \\
 &  & false-alarm rate & errors caught & false-alarm rate & errors caught \\
Dataset & SR model & [95\% CI] & [95\% CI] & [95\% CI] & [95\% CI] \\
\midrule
FS-P5 & SwinIR (FS-P5) & 0.098 [0.074, 0.127] & 0.824 [0.771, 0.870] & 0.098 [0.076, 0.125] & 0.568 [0.503, 0.629] \\
 & EDSR (IXI) & 0.096 [0.071, 0.126] & 0.820 [0.772, 0.864] & 0.099 [0.077, 0.127] & 0.565 [0.512, 0.617] \\
 & EDSR (ZS) & 0.100 [0.077, 0.130] & 0.786 [0.735, 0.834] & 0.097 [0.073, 0.126] & 0.550 [0.490, 0.611] \\
 & Real-ESRGAN (ZS) & 0.099 [0.071, 0.131] & 0.956 [0.934, 0.975] & 0.100 [0.078, 0.126] & 0.400 [0.358, 0.442] \\
\midrule
MSD & SwinIR (MSD) & 0.100 [0.086, 0.114] & 0.546 [0.483, 0.607] & 0.097 [0.083, 0.111] & 0.527 [0.472, 0.584] \\
 & EDSR (IXI) & 0.105 [0.090, 0.121] & 0.575 [0.510, 0.639] & 0.105 [0.091, 0.120] & 0.601 [0.546, 0.655] \\
 & EDSR (ZS) & 0.101 [0.088, 0.114] & 0.625 [0.568, 0.679] & 0.099 [0.087, 0.113] & 0.578 [0.522, 0.633] \\
 & Real-ESRGAN (ZS) & 0.099 [0.085, 0.114] & 0.572 [0.519, 0.627] & 0.103 [0.090, 0.118] & 0.537 [0.485, 0.590] \\
\midrule
Knee & EDSR & 0.100 [0.095, 0.105] & 0.845 [0.820, 0.869] & 0.100 [0.095, 0.105] & 0.880 [0.860, 0.899] \\
 & SwinIR & 0.099 [0.094, 0.104] & 0.870 [0.851, 0.889] & 0.100 [0.096, 0.105] & 0.914 [0.900, 0.927] \\
 & SRCNN & 0.099 [0.095, 0.104] & 0.876 [0.855, 0.894] & 0.100 [0.096, 0.105] & 0.902 [0.886, 0.916] \\
\bottomrule
\end{tabular}%
}
\par\smallskip\parbox{\linewidth}{\scriptsize The threshold is the $\lceil (1-a)(n+1) \rceil / n$ quantile of the scores of correctly diagnosed calibration images, with $a = 0.10$. An image is flagged when its score is above the threshold. Confidence intervals come from a bootstrap over patient groups. ZS: zero-shot. This analysis is exploratory.}
\end{table}
}{}
\IfFileExists{tables/T4_mismatch.tex}{\begin{table}[!htbp]
\centering
\caption{Effect of a wrong acquisition assumption on the first knee fold (Experiment~4, exploratory). The table gives the gain over the best baseline and the alarm results for each condition.}
\label{tab:T4_mismatch}
\footnotesize
\setlength{\tabcolsep}{6pt}
\adjustbox{max width=\linewidth}{%
\begin{tabular}{llcccccc}
\toprule
 &  & Gain over best &  & $S_{\mathrm{post}}$ & $S_{\mathrm{post}}$ & MAX & MAX \\
Condition & What changed & baseline [95\% CI] & $p$ & false alarms & errors caught & false alarms & errors caught \\
\midrule
M0 & Nothing (as assumed) & 0.090 [0.074, 0.104] & $<$0.001 & 0.106--0.109 & 0.924--0.940 & 0.111--0.120 & 0.967--0.977 \\
M1 & Unknown filter (Tukey 0.5) & 0.052 [0.033, 0.070] & $<$0.001 & 0.115--0.123 & 0.745--0.765 & 0.118--0.121 & 0.782--0.783 \\
M2 & Smaller box ($72 \times 72$ of $80 \times 80$) & 0.087 [0.068, 0.105] & $<$0.001 & 0.112--0.117 & 0.888--0.908 & 0.120--0.122 & 0.940--0.948 \\
M1k & Filter known to \methodname{} & 0.113 [0.090, 0.132] & n/a & 0.112--0.114 & 0.892--0.913 & 0.119--0.120 & 0.956--0.960 \\
\bottomrule
\end{tabular}%
}
\par\smallskip\parbox{\linewidth}{\scriptsize Test slices of the first knee fold only, with reader R1. The alarm columns give the range over the three knee SR models. The alarm is calibrated again for each condition on the calibration subset of that fold. The $p$-value for M1k is not available.}
\end{table}
}{}
\IfFileExists{tables/T5b_posterior_failure.tex}{\begin{table}[!htbp]
\centering
\caption{How often the posterior samples agree on a wrong diagnosis (reader R1). A failure is counted when at least 90\% of the samples give the same wrong diagnosis. The knee value was planned in advance, and the others are exploratory.}
\label{tab:T5b_posterior_failure}
\footnotesize
\setlength{\tabcolsep}{6pt}
\adjustbox{max width=\linewidth}{%
\begin{tabular}{lc}
\toprule
 & Failure rate \\
Dataset & [95\% CI] \\
\midrule
FS-P5 & 0.062 [0.043, 0.085] \\
MSD & 0.143 [0.127, 0.161] \\
Knee & 0.035 [0.032, 0.039] \\
\bottomrule
\end{tabular}%
}
\par\smallskip\parbox{\linewidth}{\scriptsize With 8 samples, a failure needs all 8 samples to give the same wrong diagnosis. With 16 samples, it needs at least 15.}
\end{table}
}{}
\FloatBarrier
\IfFileExists{tables/S2_alarm_calibration.tex}{\begin{table}[!htbp]
\centering
\caption{The alarm when the threshold is set on images outside the test set ($S_{\mathrm{post}}$, reader R1): the validation patients for FS-P5 and the planned calibration subset for the knee. ZS: zero-shot.}
\label{tab:S2_alarm_calibration}
\footnotesize
\setlength{\tabcolsep}{3.5pt}
\adjustbox{max width=\linewidth}{%
\begin{tabular}{llcc}
\toprule
 &  & $S_{\mathrm{post}}$ & $S_{\mathrm{post}}$ \\
 &  & false-alarm rate & errors caught \\
Dataset & SR model & [95\% CI] & [95\% CI] \\
\midrule
FS-P5 & EDSR (IXI) & 0.097 [0.071, 0.131] & 0.829 [0.783, 0.871] \\
 & EDSR (ZS) & 0.106 [0.081, 0.136] & 0.799 [0.748, 0.848] \\
 & Real-ESRGAN (ZS) & 0.081 [0.057, 0.109] & 0.846 [0.802, 0.885] \\
\midrule
Knee & EDSR & 0.100 [0.095, 0.105] & 0.844 [0.819, 0.867] \\
 & SwinIR & 0.104 [0.100, 0.109] & 0.891 [0.874, 0.907] \\
 & SRCNN & 0.104 [0.099, 0.108] & 0.883 [0.864, 0.901] \\
\bottomrule
\end{tabular}%
}
\par\smallskip\parbox{\linewidth}{\scriptsize SwinIR (FS-P5) is not included, because its outputs on the validation images came from a model trained on another fold. The threshold and confidence intervals are computed as in Table~\ref{tab:T3_conformal_alarm}. This analysis is exploratory.}
\end{table}
}{}
\IfFileExists{tables/S1_per_fold.tex}{\begin{table}[!htbp]
\centering
\caption{Gain over the best baseline in each fold, for $S_{\mathrm{post}}$ and MAX with reader R1 (exploratory).}
\label{tab:S1_per_fold}
\footnotesize
\setlength{\tabcolsep}{6pt}
\adjustbox{max width=\linewidth}{%
\begin{tabular}{llcccccccc}
\toprule
 &  & Test & Patient & SR-caused & Gain of $S_{\mathrm{post}}$ &  & Gain of MAX &  & Best baseline \\
Dataset & Fold & images & groups & errors & [95\% CI] & $p$ & [95\% CI] & $p$ & per SR model \\
\midrule
FS-P5 & all &  &  & 3335 & Table~\ref{tab:main} &  & 0.084 [0.059, 0.111] & $<$0.001 & E/E/E/I \\
 & 0 & 615 & 40 & 425 & 0.095 [0.056, 0.141] & $<$0.001 & 0.036 [0.010, 0.064] & 0.006 & T/T/T/I \\
 & 1 & 615 & 41 & 788 & 0.069 [0.037, 0.104] & $<$0.001 & 0.012 [-0.020, 0.040] & 0.450 & E/E/E/I \\
 & 2 & 613 & 39 & 681 & 0.110 [0.070, 0.166] & $<$0.001 & 0.044 [0.008, 0.088] & 0.014 & I/I/I/I \\
 & 3 & 609 & 39 & 655 & 0.177 [0.132, 0.235] & $<$0.001 & 0.118 [0.071, 0.165] & $<$0.001 & E/E/I/M \\
 & 4 & 609 & 40 & 786 & 0.171 [0.110, 0.225] & $<$0.001 & 0.066 [0.022, 0.109] & 0.002 & E/E/E/I \\
\midrule
MSD & all &  &  & 1602 & Table~\ref{tab:main} &  & 0.066 [0.052, 0.079] & $<$0.001 & M/M/T/T \\
 & 0 & 917 & 72 & 335 & 0.075 [0.036, 0.107] & $<$0.001 & 0.076 [0.050, 0.102] & $<$0.001 & T/T/T/T \\
 & 1 & 913 & 71 & 316 & 0.035 [-0.000, 0.067] & 0.053 & 0.056 [0.029, 0.082] & $<$0.001 & M/M/T/T \\
 & 2 & 956 & 72 & 342 & 0.031 [-0.012, 0.076] & 0.151 & 0.049 [0.020, 0.083] & $<$0.001 & M/M/M/T \\
 & 3 & 898 & 65 & 336 & 0.057 [0.025, 0.086] & $<$0.001 & 0.038 [0.016, 0.061] & $<$0.001 & M/M/M/T \\
 & 4 & 923 & 64 & 273 & 0.061 [0.027, 0.097] & $<$0.001 & 0.080 [0.055, 0.105] & $<$0.001 & M/T/M/T \\
\midrule
Knee & all &  &  & 5879 & Table~\ref{tab:main} &  & 0.049 [0.041, 0.056] & $<$0.001 & T/T/T \\
 & 0 & 7729 & 112 & 1394 & M0 in Table~\ref{tab:T4_mismatch} &  & 0.092 [0.078, 0.106] & $<$0.001 & E/M/T \\
 & 1 & 7661 & 111 & 1206 & 0.036 [0.027, 0.046] & $<$0.001 & 0.015 [0.006, 0.024] & $<$0.001 & E/I/T \\
 & 2 & 7392 & 111 & 1240 & 0.026 [0.013, 0.040] & $<$0.001 & 0.012 [0.001, 0.023] & 0.033 & M/T/T \\
 & 3 & 7438 & 111 & 1093 & 0.042 [0.028, 0.054] & $<$0.001 & 0.040 [0.028, 0.052] & $<$0.001 & T/T/T \\
 & 4 & 7555 & 111 & 946 & 0.032 [0.012, 0.051] & 0.002 & 0.034 [0.020, 0.048] & $<$0.001 & M/M/E \\
\bottomrule
\end{tabular}%
}
\par\smallskip\parbox{\linewidth}{\scriptsize Gain: AUROC of the score minus AUROC of the best baseline. The best baseline is chosen again inside each fold and is listed for each SR model in the order of Table~\ref{tab:main}. E: entropy. M: one minus the highest probability. T: test-time augmentation. I: ensemble disagreement. Confidence intervals come from a bootstrap over the patient groups of each fold (10,000 resamples). The rows marked ``all'' pool the five folds, and their gain of $S_{\mathrm{post}}$ is given in Table~\ref{tab:main}.}
\end{table}
}{}

\end{document}